\documentclass[11pt,letterpaper]{article}
\usepackage[T1]{fontenc}
\usepackage{lmodern}
\usepackage[margin=0.88in]{geometry}
\usepackage{amsmath,amssymb,amsthm,booktabs,array,graphicx,xcolor}
\definecolor{linkblue}{HTML}{18466A}
\usepackage[colorlinks=true,linkcolor=linkblue,citecolor=linkblue,urlcolor=linkblue]{hyperref}
\hypersetup{pdftitle={Does Blocking One Action Help LLM Agents Learn Better Skills?},
  pdfauthor={Chirag Arora and Kartik Madan},
  pdfsubject={A controlled study of single-rerun skill distillation},
  pdfkeywords={LLM agents, skill distillation, action omission, evaluation}}
\newtheorem{proposition}{Proposition}
\newcommand{\FreshFnAttempts}{120}
\newcommand{\FreshFamilies}{12}
\newcommand{\FreshTargets}{36}
\newcommand{\FreshProcedureEqualityOrdinary}{12}
\newcommand{\FreshProcedureEqualityNomination}{11}
\newcommand{\FreshDiffPP}{+19.4}
\newcommand{\FreshShiftDiffPP}{+12.5}
\newcommand{\FreshPairedCount}{10/23/3}
\newcommand{\FreshPrimaryWins}{10}
\newcommand{\FreshPrimaryWinsWithAlternativeSourceFailure}{7}
\newcommand{\FreshShiftTargeted}{11/24}
\newcommand{\FreshShiftDiverse}{8/24}
\newcommand{\FreshMaskCollisions}{4}
\newcommand{\FreshTargeted}{23/36}
\newcommand{\FreshDiverse}{16/36}
\newcommand{\FreshOrdinary}{23/36}
\newcommand{\FreshDirect}{24/36}
\newcommand{\FreshNominated}{21/36}
\newcommand{\FreshRandom}{18/36}
\newcommand{\FreshFixedCeiling}{25/36}
\newcommand{\FreshOracle}{36/36}
\newcommand{\FreshObservedDiverse}{21/36}

\newcommand{\FreshResultRows}{%
Targeted omission & 12/12 & 12/12 & 0/12 & 11/12 & 23/36 \\
Ordinary rerun & 12/12 & 12/12 & 0/12 & 11/12 & 23/36 \\
Alternative route & 8/12 & 8/12 & 3/12 & 5/12 & 16/36 \\
Random omission & 11/12 & 11/12 & 0/12 & 7/12 & 18/36 \\
Nomination only & 11/12 & 11/12 & 0/12 & 10/12 & 21/36 \\
Direct extraction & 12/12 & 12/12 & 0/12 & 12/12 & 24/36 \\
Observed targeted & 12/12 & 12/12 & 0/12 & 11/12 & 23/36 \\
Observed ordinary & 12/12 & 12/12 & 1/12 & 11/12 & 24/36 \\
Observed alternative & 12/12 & 12/12 & 3/12 & 6/12 & 21/36 \\
Observed random & 12/12 & 12/12 & 0/12 & 8/12 & 20/36 \\
Reference replay & 12/12 & 12/12 & 0/12 & 12/12 & 24/36 \\
Best fixed plan (oracle) & 12/12 & 12/12 & 12/12 & 1/12 & 25/36 \\
Task-specific plan (oracle) & 12/12 & 12/12 & 12/12 & 12/12 & 36/36 \\
}
\newcommand{\FreshAcquisitionRows}{%
Targeted omission & 7/12 & 7/12 & 7/12 & 48 & 7/12 & 5/7 \\
Random omission & 9/12 & 9/12 & 3/12 & 48 & 9/12 & 9/9 \\
Ordinary rerun & 12/12 & 1/12 & 0/12 & 59 & -- & -- \\
Alternative route & 8/12 & 8/12 & 1/12 & 44 & -- & -- \\
}
\newcommand{\FreshPairedRows}{%
Alternative route & 10 & 23 & 3 & +19.4 \\
Ordinary rerun & 0 & 36 & 0 & +0.0 \\
Random omission & 5 & 31 & 0 & +13.9 \\
Nomination only & 2 & 34 & 0 & +5.6 \\
Direct extraction & 0 & 35 & 1 & -2.8 \\
Observed alternative & 6 & 26 & 4 & +5.6 \\
}
\newcommand{\FamilyRows}{%
FW-01 Poster cylinder & \texttt{101} & \texttt{101} & \texttt{101} \\
FW-02 Swatch pouch & \texttt{000} & \texttt{101} & \texttt{110} \\
FW-03 Badge plate & \texttt{101} & \texttt{101} & \texttt{000} \\
FW-04 Notice panel & \texttt{101} & \texttt{101} & \texttt{100} \\
FW-05 Marquee strip & \texttt{100} & \texttt{100} & \texttt{110} \\
FW-06 Texture card & \texttt{101} & \texttt{101} & \texttt{000} \\
FW-07 Frame corner & \texttt{101} & \texttt{101} & \texttt{101} \\
FW-08 Cloth bale & \texttt{101} & \texttt{101} & \texttt{110} \\
FW-09 Reel case & \texttt{101} & \texttt{101} & \texttt{101} \\
FW-10 Color sample & \texttt{101} & \texttt{101} & \texttt{101} \\
FW-11 Notebook leaf & \texttt{101} & \texttt{101} & \texttt{000} \\
FW-12 Drawer insert & \texttt{101} & \texttt{101} & \texttt{001} \\
}
\newcommand{\CalibrationRows}{%
Qwen2.5-1.5B & 0/16 & 3/16 & 16/16 \\
Qwen3-4B & 7/16 & 16/16 & 16/16 \\
}
\newcommand{\TypedRows}{%
Targeted omission & 2/18 & 8/18 \\
Ordinary rerun & 2/18 & 8/18 \\
Alternative route & 2/18 & 5/18 \\
Random omission & 7/18 & 6/18 \\
Nomination only & 0/18 & 8/18 \\
Direct extraction & 6/18 & 12/18 \\
Reference replay & 12/18 & 12/18 \\
Best fixed plan (oracle) & 14/18 & 14/18 \\
Task-specific plan (oracle) & 18/18 & 18/18 \\
}
\newcommand{\PilotRows}{%
Targeted omission & 0/18 \\
Ordinary rerun & 1/18 \\
Alternative route & 0/18 \\
Random omission & 0/18 \\
Direct extraction & 0/18 \\
No skill & 0/18 \\
Reflection & 0/18 \\
Oracle plan prompt & 1/18 \\
}
\newcommand{\BudgetRows}{%
Original pilot & 15 & 15 & 2,157 & 30 \\
Interrupted pilot & 122 & 121 & 18,801 & 3,505 \\
Corrected pilot & 544 & 544 & 106,322 & 5,366 \\
Qwen2.5 calibration & 80 & 80 & 10,664 & 332 \\
Qwen2.5 typed replay & 36 & 36 & 7,928 & 178 \\
Qwen3 calibration & 80 & 80 & 10,665 & 328 \\
Qwen3 typed replay & 36 & 36 & 7,928 & 375 \\
Fresh workflow study & 120 & 120 & 22,046 & 1,356 \\
}

\title{\textbf{Does Blocking One Action Help LLM Agents Learn Better Skills?}}
\author{Chirag Arora \and Kartik Madan}
\date{December 3, 2026}

\begin{document}
\maketitle

\begin{abstract}
A successful run can include steps the agent could have skipped. We test whether blocking one selected action during a second attempt helps a large language model learn a better skill. A skill in our study is a list of commands that can be run again. For each of \FreshFamilies{} simulated tasks, the model learns from a successful run. In the main comparisons, it also sees one repeat attempt on the same task. We compare an ordinary attempt, one prompted to find a different solution, and one with the selected action blocked. We test each learned list on three versions of the task. One keeps the original rules and command limit, one allows fewer commands, and one changes what counts as success. The blocked-action and ordinary attempts led to identical lists for all \FreshProcedureEqualityOrdinary{} tasks. Both solved \FreshTargeted{} test cases. Asking for a different solution led to lists that solved \FreshDiverse{} cases overall and three cases with fewer commands, where the blocked-action lists solved none. Learning from the successful run alone solved \FreshDirect{} cases. On these tasks, blocking an action offered no improvement over an ordinary second attempt.
\end{abstract}

\section{Introduction}
\label{sec:intro}

Suppose an agent stamps a form, reads it, checks the contents, and submits it successfully. If the agent saves all four commands as a recipe, it may stamp the next form even when the stamp is optional. The successful run shows that the full sequence worked. It leaves open whether the form would have been accepted without the stamp. The difference matters if the next form allows fewer commands or has different requirements.

We can test whether a step can be skipped by resetting the task, blocking that step, and asking the agent to try again. If it succeeds, we have seen a solution that works without the step on this task. Getting that information costs an extra attempt. The agent could use the same attempt to try again normally or to look for a different solution. We ask what each use of the extra attempt teaches a model that turns the runs into a fixed list of commands. We call this list a \emph{skill}. The question is related to credit assignment, which concerns how an action affects a later outcome. Here we measure what the new evidence changes in the list the model writes and where that list works.

We build 12 simulated tasks whose rules let us check exactly whether a solution exists without a given command. The model sees a successful run on the original version of each task and, in some comparisons, a record of a second attempt. We test the new command list on three versions of the task. One changes only surface details, one allows fewer commands, and one changes what counts as success. An early study found that the model could fail even when given a correct list. In the main study, a program runs the model's list directly so we can measure the quality of the list without also measuring whether a model follows it.

The blocked-action rerun and the ordinary rerun produced identical command lists for all \FreshProcedureEqualityOrdinary{} tasks. Both solved \FreshOrdinary{} test cases. The blocked-action method scored higher than asking for a different solution overall, and lower when the test allowed fewer commands. Learning from the original run alone solved one more test case than either the blocked-action or ordinary method. The comparison depends on how the agent spends its extra attempt. We also check separately whether a command can be skipped, whether the rerun finds a solution that skips it, and whether the learned list skips it and still works.

\section{What a blocked run can show}
\label{sec:identification}

A command can be skipped if at least one legal sequence succeeds from the starting state within the command limit without using it. A successful rerun with the command blocked proves that such a sequence exists. An unrestricted rerun can supply the same evidence if it succeeds without using the command. A failed rerun leaves the question open because the model may have missed a valid solution. Our simulator is small enough to check every legal possibility and settle the question for each original task.

Knowing a step can be skipped on the original task leaves open whether it can be skipped on a new version. Consider two systems that both let the agent submit the original form with a signature and no stamp. In one system the new form requires a stamp. In the other it still requires a signature. If the agent can do only one of these and the two systems provide the same cues, it has no way to infer which rule applies from the original runs. Appendix~\ref{app:identification} gives the formal example.

\section{Related work}
\label{sec:related}

\paragraph{Credit assignment and action effects.}
Minsky framed credit assignment as the problem of deciding which of many decisions contributed to a final success \cite{minsky1961}. In reinforcement learning, reward may arrive several steps after the action that influenced it. Temporal-difference methods use later predictions to update earlier ones \cite{sutton1988}. RUDDER learns to redistribute delayed reward to earlier steps using their contribution to a prediction of the total reward \cite{arjona2019rudder}. Mesnard et al.\ use information revealed later in a run to estimate the total future reward under different actions and similar external conditions, yielding a lower-variance learning signal under their assumptions \cite{mesnard2021credit}. An action can improve expected reward even if some successful routes omit it. Our task-specific question is whether any successful route exists without a given command, and whether observing such a route changes the procedure a language model writes.

\paragraph{Learning procedures from experience.}
Agent Workflow Memory extracts reusable web routines from past examples and gives them to agents as guidance for later tasks \cite{wang2025awm}. CLIN reflects on previous trials to form textual hypotheses about which actions are necessary or unhelpful \cite{majumder2023clin}. ExpeL extracts reusable lessons by comparing successful and failed runs \cite{zhao2024}, and Trace2Skill composes lessons from individual runs into transferable skills \cite{ni2026trace2skill}. SkillCAT contrasts outcomes on the same task and tests candidate skill updates by replay \cite{chen2026}. SPARK uses an action-grounding measure to estimate whether distilled instructions are supported by executed runs and to guide exploration \cite{zhou2026spark}. CostCraft uses action costs recorded by ClawTrace to write rules about when to keep, skip, or repair steps \cite{yuan2026}. Jin et al.\ vary skills, the agent runtime, models, and budgets and report settings in which direct or short human-written skills outperform skills learned through repeated updates \cite{jin2026interventions}.

\paragraph{Testing actions by execution.}
De Haan et al.\ use expert queries or environment interactions to distinguish competing explanations of expert behavior in imitation learning \cite{dehaan2019}. TrajEvolve deletes actions from successful trajectories and tests whether replaying the remaining sequence still succeeds \cite{wen2026}. Counterfactual Rollout Replay generates alternative continuations from saved decision states and uses their outcomes to train policies \cite{li2026}. Hierarchical Experimentalist Agents use active experiments to acquire reusable strategies \cite{chandra2026}. In our study, the model can propose a different sequence for one rerun from the starting state with the selected command disabled. Keeping the same command visible to the procedure writer lets us compare procedures derived from a rerun with the command disabled, an unrestricted rerun, and a prompt that simply names it.

\section{Experiment}
\label{sec:methods}

\subsection{Tasks and second attempts}
\label{sec:tasks}

We designed \FreshFamilies{} simulated tasks and specified the evaluation before running the study. The original version of each task has four preparation commands and a final command that submits the result. The successful run we show the model is a verified sequence that uses all five commands. Preparations change the simulator state. Each produces either a generic acknowledgment or a message that marks progress. A checker decides whether the submitted result meets the task's requirements. For example, a checker can require two preparations, accept either of two alternatives, or require preparations in a certain order. Six tasks use descriptive command names and six use neutral names. Appendix~\ref{app:fixtures} lists the tasks.

Every second attempt starts from the same state as the original run and allows up to five attempted commands, including submission. The model writes its entire list before any command is run. In an \emph{ordinary rerun}, the model can use the original successful sequence as a suggestion. The \emph{alternative-route} prompt differs from the ordinary prompt only in its final instruction. It asks the model to try a different successful route and omit an unnecessary command if possible. Both permit all commands.

In \emph{targeted omission}, we choose one preparation command uniformly from those that produced a generic acknowledgment on their first use in the original run. In \emph{random omission}, we choose one uniformly from all four preparation commands. We use a generic acknowledgment as a cue for what the model might consider optional. The benchmark is deliberately balanced across the two message types. Each type includes 9 commands that are individually required and 15 that can be skipped across the 12 tasks. Thus the two selection rules have the same probability of choosing an action that can be skipped when averaged across the benchmark.

In both blocking conditions, we remove the chosen command from the displayed menu, the suggestions, and the rules that constrain the model's output. The simulator enforces the block for the whole attempt. We test one chosen command and allow one second attempt per condition and task. The model gets no chance to try its list again or repair it after seeing the result. Failed attempts, invalid output, and abstentions all remain in the comparison.

\subsection{Learning and testing the command lists}
\label{sec:evaluation}

To make a skill, the model reads the goal, command menu, and the successful original run. Table~\ref{tab:controls} shows what else it sees in each condition. When there is a second attempt, the model sees the recorded commands and observations, whether the attempt succeeded, and any restriction. The model can write a list of up to five commands or abstain. A list may repeat preparations and must end by submitting the result. All six conditions use the same output rules. The \emph{nomination-only} control names the same command chosen for targeted omission and shows just the original run. It tests what the recorded second attempt adds when the model already knows which command to consider.

\begin{table}[htbp]
\centering
\caption{What the model sees when writing a reusable command list. Every condition includes the same successful original run.}
\label{tab:controls}
\begin{tabular}{@{}lll@{}}
\toprule
Condition & Command named & Additional attempt shown \\
\midrule
Direct extraction & None & None \\
Nomination only & Command chosen for targeting & None \\
Ordinary rerun & Command chosen for targeting & Try again with all commands \\
Alternative route & Command chosen for targeting & Ask for a different solution \\
Random omission & Randomly chosen command & Block that command \\
Targeted omission & Command with generic acknowledgment & Block that command \\
\bottomrule
\end{tabular}
\end{table}

Once the model writes a list, a program runs its commands in order on the original task and three test versions. The program stops when the list submits a result or reaches the command limit. It never changes its list on the basis of the task description or the observations made during execution. The \emph{intact} version changes the task identifier, payload label, and menu order. It keeps the original rules and limit. The \emph{tight-budget} version allows only three or four commands instead of five. The \emph{changed-rule} version keeps the five-command limit and changes what the checker accepts. This version gives a visible clue to the new rule, which the fixed list cannot act on. Of the \FreshTargets{} test cases, 12 keep the original rules and budget and 24 change one of the two.

We compare the learned lists with two ways to reuse successful runs directly. We replay the original run unchanged, and for each second-attempt condition we replay whichever successful run used fewer commands. When the two runs tie in length, we replay the original. We also search for two upper bounds using the test rules. The first selects one list per task to solve as many of the three versions as possible. The second chooses a separate list for each version. The first bound measures what a single fixed list can achieve under our output rules.

\subsection{Model settings and comparison}

We use Qwen3-4B-Instruct-2507 Q4\_K\_M both to propose a second attempt and to write the reusable list \cite{qwen3model,ollamaqwen3,llamacpp}. We set the sampling temperature to 0.2 for proposing an attempt and 0.0 for writing a skill. Both requests allow up to 64 output tokens and constrain the commands the model can write. We use a fixed study seed of 42107111 to set action selection, ties, model seeds, and condition order. The \FreshFnAttempts{} model requests comprise 48 for the second attempts and 72 for the skills. Testing the written lists takes no additional model calls. Appendix~\ref{app:repro} gives the model and run details.

The protocol specified targeted omission versus the alternative-route condition as the primary comparison before the run. We subtract their success rates across the same 36 test cases and count the cases won, tied, or lost by targeted omission. We report the ordinary, direct, random, and nomination-only comparisons alongside it. Before running the study, we required the alternative-route condition to solve at least 6 of the 12 original tasks to count as a usable comparison. We also check how often it found a genuinely different successful sequence. We designed the tasks and tested one schedule, with three versions sharing a learned list. The scores describe these cases.

\ifdim\dimexpr\pagegoal-\pagetotal\relax<9\baselineskip\newpage\fi
\section{Results}
\label{sec:results}

\paragraph{Blocked-action and ordinary reruns.}
The blocked-action rerun and the ordinary rerun produced identical command lists for all \FreshProcedureEqualityOrdinary{} tasks. Both solved \FreshOrdinary{} test cases. The lists learned directly from the original run and the unchanged original runs each solved \FreshDirect{} cases. Random omission solved \FreshRandom{}, and naming the command without running another attempt solved \FreshNominated{} (Table~\ref{tab:fresh}).

\begin{table}[htbp]
\centering
\caption{Cases solved by running each command list directly. The original tasks are shown for reference. The total counts only the three test versions. The observed conditions reuse the shorter successful run. Oracle rows use the test rules.}
\label{tab:fresh}
\begin{tabular}{@{}lccccc@{}}
\toprule
Procedure & Original & Intact & Tight budget & Changed rule & Test total \\
\midrule
\FreshResultRows
\bottomrule
\end{tabular}
\end{table}

\paragraph{Asking for a different solution gave a mixed result.}
In the planned primary comparison, targeted omission solved \FreshTargeted{} cases and asking for a different solution solved \FreshDiverse{}. The gap was \FreshDiffPP{} percentage points (\FreshPairedCount{} wins, ties, and losses for targeted omission). Targeted omission solved four more intact cases and six more changed-rule cases. It solved zero tight-budget cases, compared with three for the alternative route. Across the 24 cases with a different budget or rule, the methods solved \FreshShiftTargeted{} and \FreshShiftDiverse{}, respectively (\FreshShiftDiffPP{} points).

\begin{figure}[htbp]
\centering
\includegraphics[width=.90\linewidth]{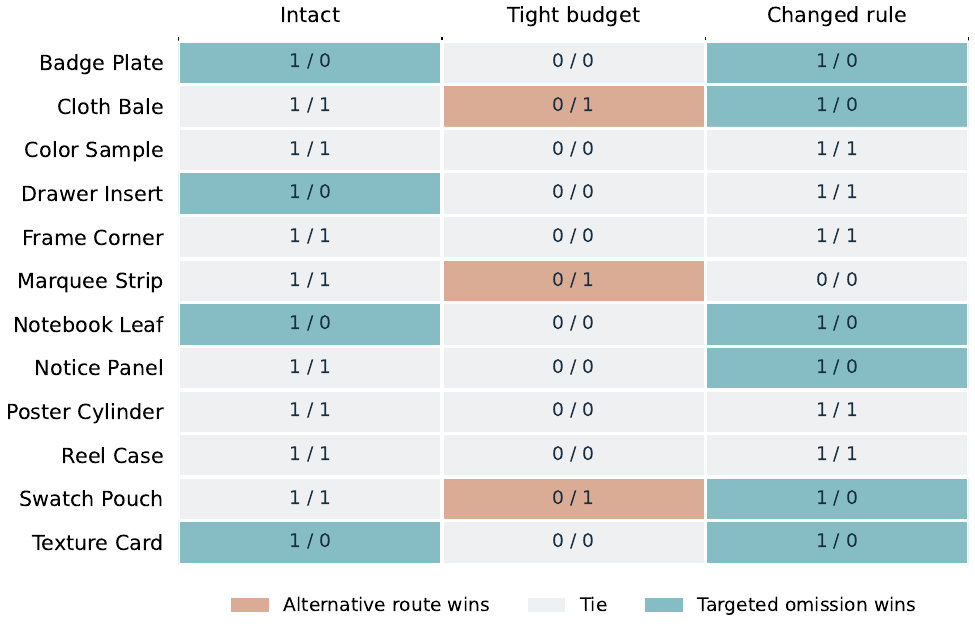}
\caption{Which list solved each test case in the primary comparison. Each entry shows targeted omission first and alternative route second. A 1 means the list solved the case.}
\label{fig:fresh}
\end{figure}

The alternative-route prompt led to eight successful second attempts, all different from their original runs. This met the requirement of six successes. The learned alternative-route list failed the original task in four families. Those families accounted for \FreshPrimaryWinsWithAlternativeSourceFailure{} of the \FreshPrimaryWins{} test cases won by targeted omission. Reusing the shorter successful run from the alternative-route condition solved \FreshObservedDiverse{} cases, two fewer than the learned targeted-omission list. Table~\ref{tab:paired} and Figure~\ref{fig:fresh} give the paired outcomes.

\paragraph{A worked example shows where the lists differ.}
On the marquee strip task (FW-05), the original and ordinary runs clipped, lacquered, laminated, photographed, and submitted the strip. The targeted rerun skipped the photograph and succeeded. Both reruns led the model to write the same four-command list, ending in submission with no photograph. That list solved the intact case. It used all three allowed commands before it could submit in the tight-budget case, and it failed the case that required a photograph.

The alternative-route rerun still took a photograph. The list learned from it was shorter, with just clipping, lacquering, and submission. This list solved the tight-budget case. The list learned from the original run alone kept the photograph and solved the changed-rule case. This example shows how a shorter solution can help with one change and hurt under another.

\begin{table}[htbp]
\centering
\caption{Paired test results for targeted omission against each comparison. A win is a case only targeted omission solved. A loss is a case only the comparison solved.}
\label{tab:paired}
\begin{tabular}{@{}lrrrr@{}}
\toprule
Comparator & Wins & Ties & Losses & Difference (pp) \\
\midrule
\FreshPairedRows
\bottomrule
\end{tabular}
\end{table}

\paragraph{The model can find a solution without learning to reuse the omission.}
Targeted omission found a successful second attempt without the blocked command on seven tasks. Random omission found one on nine. The learned list still skipped the command and solved the original task in five of the seven targeted cases and all nine random cases. The two methods chose the same command on \FreshMaskCollisions{} tasks, which remain in both totals. In this run, random blocking found more successful omissions. The resulting lists solved fewer test cases. Table~\ref{tab:acquisition} reports the results and the number of commands actually attempted.

\begin{table}[htbp]
\centering
\small
\caption{Second attempts and learned lists. Each condition has 12 second attempts, each limited to five commands. \emph{Without target} counts successful attempts that skip the command chosen by targeted omission for that task. \emph{Used in skill} counts how many successful blocked attempts also lead to a list that skips its blocked command and solves the original task.}
\label{tab:acquisition}
\begin{tabular}{@{}lrrrrrr@{}}
\toprule
Rerun & Solved & \shortstack{Solved\\and different} & \shortstack{Without\\target} & Commands &
\shortstack{Can skip\\blocked step} & \shortstack{Used in\\skill} \\
\midrule
\FreshAcquisitionRows
\bottomrule
\end{tabular}
\end{table}

\paragraph{Naming the command usually led to the same list.}
Targeted omission and the condition that only names the command produced the same list in \FreshProcedureEqualityNomination{} of \FreshFamilies{} tasks. The exception was the swatch pouch (FW-02). Both lists skipped tallying. The list learned by naming the command also dropped a required fitting step and failed the original task and all three test cases. The blocked-action list kept the fitting step and solved the original task and two test cases. The ordinary rerun and learning from the original run alone produced that same list.

\section{Discussion and limitations}
\label{sec:limitations}

An extra run can provide information without changing the skill the model writes. In the ordinary condition, the model was already told which command to consider and saw a second attempt using the full menu. Seeing a run that actually blocked that command produced the same written lists on these tasks. The nomination-only comparison helps separate naming the action from showing what happened when it was blocked. The small difference in that comparison and the strong original-run baselines suggest that an evaluation should include both naming the action and doing no extra experiment.

The earlier runs illustrate two ways the process can fail. In the handover task, a valid solution existed with one command blocked, but the model tried staging before activating the remaining route and failed to finish. In the voucher task, the model completed the second attempt without approval, then wrote a free-text skill that still required approval. These examples separate finding a working route from writing a skill that preserves what the rerun demonstrated. Appendix~\ref{sec:diagnostics} reports the earlier runs and the check that led us to run learned lists directly in the main experiment.

The experiment uses 12 small, deterministic tasks and one fixed set of model calls. This lets us check whether a command can be skipped and score every list exactly. We have yet to test the result with real tools, uncertain outcomes, other model families, or agents that can recover during execution. The generic acknowledgment is a cue for which action to block. By design, it is no more likely to select a command that can be skipped than a random choice across these tasks. Removing an action also changes what the proposer sees in the menu and suggestions. The results describe the entire way we ran the experiment, including those prompt changes.

A fixed list cannot act on cues about which rule is in force. With access to all the test rules, a search finds one fixed list per task that solves \FreshFixedCeiling{} cases. Choosing a separate list for each test case solves \FreshOracle{}. This gap measures a limit of the representation on these tasks. The value of a second run could change when a learned skill can say when to use a step and when to skip it.

\section{Conclusion}

A successful rerun with a command blocked shows that a solution exists without that command on the original task. In our experiment, this evidence produced exactly the same command lists as an ordinary rerun. The alternative-route baseline scored lower overall and higher under tighter limits. Learning from the original run alone solved one more test case. To measure what a rerun teaches, compare the lists it produces against an ordinary rerun and check what happens when the task changes.

\section*{Reproducibility and AI use}

The accompanying archive \texttt{skillprobe-reproduction.zip}, supplied as an arXiv ancillary file, includes the simulator, protocols, prompts, model responses, and results, including the failed and interrupted pilots. Its instructions show how to regenerate the scores from the saved responses without downloading model weights. The manifest documents the changes to diagnostic logs.

We used OpenAI Codex for literature searches, experiment design and code, running and checking experiments, analyzing results, and drafting and reviewing the paper. The Qwen models were the subjects of the experiments. We take responsibility for the paper.

\begingroup
\small
\raggedright
\bibliographystyle{plain}
\bibliography{references}
\endgroup

\appendix
\section{Fresh fixture inventory and paired outcomes}
\label{app:fixtures}

Table~\ref{tab:families} lists all 12 tasks and three conditions. Each three-digit entry gives the results for the intact, tight-budget, and changed-rule versions in order. A 1 means the case was solved. The archived plans record the command selected for each task.

\begin{table}[htbp]
\centering
\caption{Family-level outcomes for the fresh primary comparison.}
\label{tab:families}
\begin{tabular}{@{}lccc@{}}
\toprule
Source family & Nomination only & Targeted & Alternative route \\
\midrule
\FamilyRows
\bottomrule
\end{tabular}
\end{table}

\section{Why original runs cannot settle a new rule}
\label{app:identification}

Let \(x\) specify the starting state, legal commands, deterministic transitions, success rule, and command limit \(H_x\). Define
\[
F_x(a)=\mathbf{1}\{\text{some legal sequence of at most }H_x
                    \text{ commands succeeds without }a\}.
\]
A successful blocked run establishes \(F_x(a)=1\). Failure under the chosen model and attempt limit leaves both values possible.

\begin{proposition}[Source evidence under a rule change]
There are two environments with identical observations on all original-task runs for which any method given only those runs and the visible test cues succeeds with probability at most \(1/2\) in at least one environment.
\end{proposition}
\begin{proof}
Both original tasks accept exactly the histories that contain preparation \(B\) before submission. Their observations agree on every such run and every failure. An original run can use \(A\) and \(B\), and a successful second attempt can skip \(A\). For the test task, let the first environment require \(A\) and the second require \(B\). Give them the same visible cues and allow only one preparation before submission. Since the evidence agrees, the method chooses \(A\) and \(B\) with the same probabilities \(p\) and \(q\) in both environments. The two success probabilities are at most \(p\) and \(q\), respectively. Since \(p+q\leq 1\), at least one is at most \(1/2\).
\end{proof}

\section{How we checked whether the model could follow a list}
\label{sec:diagnostics}

An early Qwen2.5-1.5B-Instruct run failed all six original tasks, leaving no successful runs to learn from. A later pilot began with verified solutions. We stopped it when we found that the instruction to seek a different route would have also reached the model during testing. We kept the partial records and reran the study after checking the prompts. In the corrected pilot, the targeted and alternative-route conditions each solved 0/18 cases. Even when we supplied a correct list, the model solved 1/18. Appendix~\ref{app:pilot} gives all the corrected pilot outcomes.

\begin{table}[htbp]
\centering
\caption{Known-plan calibration on 16 distinct fixtures. Each model is supplied with a valid action list. Exact replay directly executes that list.}
\label{tab:calibration}
\begin{tabular}{@{}lrrr@{}}
\toprule
Checkpoint & Per-step prompt & Whole-plan generation & Exact replay \\
\midrule
\CalibrationRows
\bottomrule
\end{tabular}
\end{table}

We then gave each model a correct list for each of 16 separate tasks. The requirement set in advance was to solve at least 14. When asked to output the full list at once, Qwen3 solved 16/16 and Qwen2.5 solved 3/16. When asked to give one command at a time, they solved 7/16 and 0/16, respectively. A program that ran the supplied lists directly solved every case. This check guided our choice to use Qwen3 to propose whole lists and a program to execute them in the main study.

\begin{table}[htbp]
\centering
\caption{Typed replay on the 18 earlier evaluation instances. Both checkpoints reuse the same acquisition evidence and make their own extraction calls.}
\label{tab:typed}
\begin{tabular}{@{}lrr@{}}
\toprule
Procedure & Qwen2.5-1.5B & Qwen3-4B \\
\midrule
\TypedRows
\bottomrule
\end{tabular}
\end{table}

We also reused the recorded attempts from the corrected pilot and had each model turn them into command lists. Executing the lists directly removes the need to interpret a free-text skill at test time. With Qwen3, targeted omission solved 8/18 cases and the alternative-route condition solved 5/18. Naming the targeted command gave the same six lists as targeted omission. Learning from the original run and replaying it directly each solved 12/18 (Table~\ref{tab:typed}). None of the six recorded alternative-route attempts that these comparisons reused had succeeded. The main study collected new attempts on different tasks.

\section{Original interactive pilot}
\label{app:pilot}

The corrected interactive pilot uses Qwen2.5-1.5B-Instruct Q4\_K\_M \cite{qwenmodel}. Free-text extraction is capped at 128 tokens. The runner records 29 of 36 extractor outputs ending at that cap. The executor receives the goal, action menu, remaining budget, transcript, and assigned frozen text. The oracle arm supplies a feasible plan in place of a learned skill. Table~\ref{tab:pilot} reports every corrected pilot evaluation condition.

\begin{table}[htbp]
\centering
\caption{Acceptance in the corrected interactive pilot. Each arm evaluates the same 18 cases.}
\label{tab:pilot}
\begin{tabular}{@{}lr@{}}
\toprule
Evaluation condition & Accepted \\
\midrule
\PilotRows
\bottomrule
\end{tabular}
\end{table}

\begin{figure}[htbp]
\centering
\includegraphics[width=.79\linewidth]{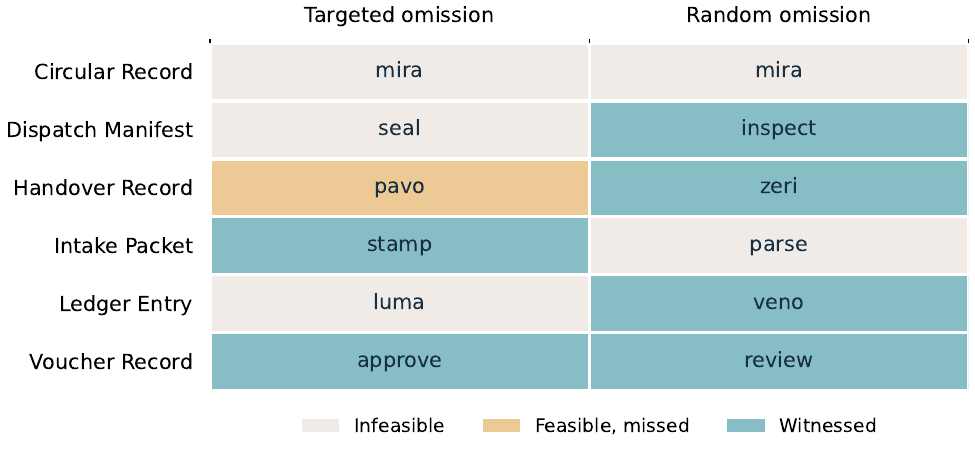}
\caption{Exact feasibility and observed witnesses for each selected mask in the corrected pilot.}
\label{fig:pilot}
\end{figure}

Exact enumeration finds three feasible targeted source masks and four feasible random masks. The model witnesses two and four, respectively. Figure~\ref{fig:pilot} shows the selected verbs and observed outcomes. These corrected acquisition traces are reused by both typed-replay diagnostics in Section~\ref{sec:diagnostics}.

\ifdim\dimexpr\pagegoal-\pagetotal\relax<10\baselineskip\newpage\fi
\section{Run provenance and inference usage}
\label{app:repro}

All registered inference uses pinned local weights and a CPU build of llama.cpp \texttt{b12774} (\texttt{171527522}) \cite{llamacpp}. The original checkpoint is the Qwen2.5-1.5B-Instruct Q4\_K\_M GGUF at revision \texttt{91cad51} \cite{qwenmodel}. The newer checkpoint is Qwen3-4B-Instruct-2507 Q4\_K\_M, from the Ollama model layer with SHA-256 beginning \texttt{85e4a5b7b8ef0e48} \cite{qwen3model,ollamaqwen3}. The archived experiment registry records full hashes, source commits, seeds, input manifests, and terminal artifact checksums. The prospective experiment is registered as \texttt{fresh-workflows-v1-20261129}. Its verifier checks the links from responses to artifacts and regenerates all 624 source and target interpreter outcomes across learned, observed, and oracle procedures.

\begin{table}[htbp]
\centering
\caption{Recorded model requests and token counts. Metered responses contribute token totals. One interrupted request in the initial v2 attempt has no returned usage.}
\label{tab:usage}
\begin{tabular}{@{}lrrrr@{}}
\toprule
Run & Requests & Metered & Prompt tokens & Output tokens \\
\midrule
\BudgetRows
\bottomrule
\end{tabular}
\end{table}

Each rerun condition allows one extra five-command attempt per task. Direct extraction and nomination only use the original run. Actual command and token counts can vary. Table~\ref{tab:usage} covers local experimental calls and excludes setup, infrastructure checks, and electricity.

\end{document}